\documentclass[letterpaper, 10 pt, conference]{ieeeconf}
\IEEEoverridecommandlockouts
\usepackage{amsmath,amssymb,graphicx,booktabs,cite}
\newcommand{\vct}[1]{\boldsymbol{#1}}
\newcommand{\ave}{\mathcal{S}}
\newcommand{\act}{\mathcal{A}}
\newcommand{\clip}{\operatorname{clip}}
\newcommand{\diag}{\operatorname{diag}}
\newcommand{\tp}{\mathsf{T}}
\newcommand{\hp}{\mathsf{H}}
\newcommand{\dev}{\mathrm{d}}
\newcommand{\rec}{\mathrm{r}}
\newcommand{\simu}{\mathrm{s}}
\newcommand{\argmin}{\operatorname*{arg\,min}}
\usepackage{hyperref}
\hypersetup{
  hidelinks,
  pdftitle={Actuator Digital Twins for High-Speed Robot Trajectory Optimization},
  pdfauthor={Qingyun Chen},
  pdfsubject={Robotics preprint},
  pdfkeywords={Actuator digital twins, robot motion control, trajectory optimization, strain-wave gearing}
}
\title{\LARGE\bfseries Actuator Digital Twins for High-Speed\\Robot Trajectory Optimization}
\author{\authorblockN{Qingyun Chen}
\authorblockA{ZeroErr Control Co., Ltd., Shenzhen, China\\
\href{mailto:chenqingyun@zeroerr.com}{\texttt{chenqingyun@zeroerr.com}}\quad
\href{https://orcid.org/0009-0004-6379-1732}{ORCID 0009-0004-6379-1732}}}
\begin{document}
\maketitle
\thispagestyle{plain}
\pagestyle{plain}
\begin{abstract}
We optimize integer joint position commands offline to improve tracking on the first execution of a timed robot trajectory. Each actuator digital twin couples the drive's position, speed, and current loops to a strain-wave transmission with dual-encoder feedback. Virtual perturbations identify how commands affect tool motion and drive demand. A regularized inverse targets tracking error and excess demand. We check current requests before saturation at each 20-kHz servo update. A six-axis robot traced two curves totaling 1.896~m in 7.05~s. For a fixed inverse-kinematic command, the root-mean-square error in predicted encoder readings was 110.84 counts under rigid tracking and 5.05 counts with the twin. In five paired trials at unchanged timing, optimizing the command reduced spatial root-mean-square tracking error from 0.9740 to 0.0831~mm (91.5\%). Reconstruction used output encoders sampled at 20~Hz and modeled structural deflection. Rigid forward kinematics alone gave a 63.0\% reduction. On a separate 66~s path, predicted peak demand reached 98.8\% of the limiting start-stop torque. Three executions yielded a reconstructed spatial root-mean-square error of 0.2567~mm.
\end{abstract}

\section{Introduction}
\begin{figure}[t]
\centering
\includegraphics[width=\columnwidth]{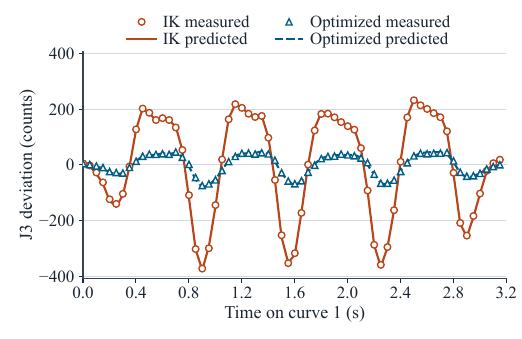}
\caption{Joint 3 on curve 1. For both commands we subtract the same rigid inverse-kinematic reference from the output. Markers show means over five runs. Lines join the predictions at matched instants.}
\label{fig:encoder}
\end{figure}

Which joint commands let a robot reach each point on time and within drive limits on its first run? In Fig.~\ref{fig:encoder}, joint 3 deviates from the rigid inverse-kinematic (IK) reference by hundreds of encoder counts. We predict these deviations and correct the commands at fixed timing and servo gains.

Time-optimal path parameterization allocates motion time under dynamic constraints \cite{pham}. At fixed timing, iterative learning control updates commands from previous executions \cite{bristow}, including for elastic joints \cite{hakvoort}, nested loops \cite{lee}, and coupled motion and force tasks \cite{chen}. Rehearsing each new path costs machine time.

Model-based precompensation \cite{verdonck} uses simulated motion. Dambly \emph{et al.} \cite{dambly} iteratively reposition spline nodes using deflections predicted by a flexible multibody model. Other methods estimate disturbances online \cite{lin} or learn joint contributions to contour error \cite{sun}. We optimize drive commands at prescribed times. A tool lagging along a straight line can have zero contour error yet miss its timed target.

Constrained learning accounts for input limits \cite{mishra}. Existing twins simulate individual strain-wave joints \cite{joint} and integrate robot mechanics, electrical dynamics, and control \cite{yang}. Preissner \emph{et al.} \cite{preissner} capture stiffness, hysteresis, friction, and kinematic error in a strain-wave gear. Here, simulated motor and output encoders close the servo loops around the transmission. At a reversal, reducing tool error can raise the current request.

We make two contributions. First, we perturb integer position commands one axis at a time in the twin to identify their effects on tool motion and current demand across axes. We invert this response to correct tracking and reduce excess demand jointly. Nonlinear replay checks the current request before saturation at all 25 servo ticks per command. Second, paired trials separate prediction at fixed command from tracking at fixed timing. We test the predicted change in output position directly against encoder readings.

\section{Optimizing Joint Position Commands}
\label{sec:method}
\subsection{Timed task}
Every 1.25~ms, the six drives apply a common index $k$ of the cyclic synchronous position command $\vct c_k\in\mathbb Z^6$ ($2^{19}$ counts/revolution). The target specifies position and axis direction. Axial roll is free, so we correct J1--J5, keep the J6 command fixed, and simulate all six drives.

Let $\vct q$ denote output angles, $\vct\eta$ structural deflections, and $\vct F(\vct q,\vct\eta)$ the corresponding tool position in meters. The orthonormal frame $\vct U$ has two in-plane axes and the outward normal. For target $\vct p^\star(t)$, the error in millimeters and the spatial root-mean-square (RMS) error are
\begin{align}
 \vct e(t)&=10^3\vct U^\tp
 [\vct F(\vct q(t),\vct\eta(t))-\vct p^\star(t)],\label{eq:err}\\
 E(\vct e)&=\left(|\act|^{-1}\sum_{i\in\act}
 \|\vct e(t_i)\|_2^2\right)^{1/2}.\label{eq:rms}
\end{align}
We score tracking on the prescribed curves ($\act$) and enforce drive limits throughout, including transfers. The first two error components give planar RMS and the third gives normal RMS.

\subsection{Closed-loop actuator model}
Each twin models separate motor and output shafts \cite{spong}. At 20~kHz it interpolates position commands and processes both encoders with their respective filters and quantizers. The position loop combines proportional feedback of output angle error with filtered velocity feedforward. The speed loop uses filtered differences of motor encoder readings \cite{mesmer}. Its current request passes through a limiter to the current loop. Both inner loops use proportional--integral control with the installed gains and filters. Voltage saturation, winding resistance and inductance, and back electromotive force govern the torque-producing current.

Let $\theta$ and $q$ be local motor and output angles and $N$ the reduction. The nominal twist is $\theta/N-q$. Kinematic errors at the second and fourth harmonics of the relative wave-generator angle $\theta-q$ shift the unloaded mesh position. After clearance and flexspline deformation, the remaining deflection loads a piecewise-linear spring. Spring--slider elements model hysteresis at reversals. Relaxation branches allow torque to decay at fixed twist, and two damped modes represent dynamic compliance. In addition to shaft friction, the model includes load-dependent mesh losses that differ between driving and backdriving.

Each 50-$\mu$s servo tick includes two 25-$\mu$s mechanical steps. The Newton multibody solver couples six rotors, six output shafts, twelve flange tilts, and ten elastic link coordinates. Shaft motion updates both encoders and the back electromotive force. A reversal on one axis can thus affect current demand on another.

For axis $j$ at tick $m$, we record the current request $I^{\dev}_{jm}$ before limiting and output-referred speed feedback $v_{jm}$. With effective motor constant $K_{t,j}$, reduction $N_j$, start--stop torque limit $T^a_j$, and speed limit $v^a_j$, define
\begin{equation}
 R=\max_{j,m}\frac{N_j K_{t,j}|I^{\dev}_{jm}|}{T^a_j},
 \qquad V=\max_{j,m}\frac{|v_{jm}|}{v^a_j}.
 \label{eq:ratios}
\end{equation}
The numerator of $R$ represents output-equivalent drive demand. Torque at the load also depends on rotor acceleration and transmission losses. We require $R,V\leq1$ and check current and voltage clipping separately.

\subsection{Local response from virtual perturbations}
From a common initial state we run one nominal replay and five more perturbing J1--J5 individually. We filter Gaussian noise in both directions with a fourth-order Butterworth filter, scale it, taper both ends, and round to counts. The paired task uses a 75-Hz cutoff, 4.2-count standard deviation, and 88-sample taper.

At 800~Hz, $\vct y$ for this task contains three position errors (mm), two in-plane tool-axis projections scaled by $10^3$, and signed current requests and output speeds for J1--J5 normalized by $T^a_j/(N_jK_{t,j})$ and $v^a_j$, respectively. We divide input increments by 120 counts.

Following frequency-domain learning methods \cite{blanken,tsurumoto}, we compute short-time Fourier transforms with a 1024-point Hann window. At each time-frequency bin, let $X_j$ be the scaled perturbation spectrum and $\Delta Y_{aj}$ the change in output $a$ due to input $j$. We estimate
\begin{equation}
 H_{0,aj}=\frac{\ave(\Delta Y_{aj}X_j^*)}
 {\ave(|X_j|^2)+\epsilon}.\label{eq:probe}
\end{equation}
Here $\ave$ denotes Gaussian smoothing across time and frequency. With input and output spectral changes $\vct v$ and $\Delta\vct Y$ from the preceding operating point, each nonlinear replay updates the response as
\begin{align}
 \vct G&=\ave(\vct v\vct v^\hp),\quad
 \lambda=\lambda_0+\lambda_1\operatorname{tr}(\vct G),\nonumber\\
 \vct H&=[\ave(\Delta\vct Y\vct v^\hp)+\lambda\vct H_{\rm ref}]
 (\vct G+\lambda\vct I)^{-1}.\label{eq:secant}
\end{align}
Here $\hp$ denotes the conjugate transpose. The prior $\vct H_{\rm ref}$ retains the response in weakly excited directions. Table~\ref{tab:settings} lists both configurations.

\begin{table}[t]
\caption{Local response and inverse settings}
\label{tab:settings}
\centering
\begin{tabular*}{\columnwidth}{@{\extracolsep{\fill}}lrr@{}}
\toprule
Quantity & Paired curves & Long path\\
\midrule
Inputs / outputs & $5/15$ & $5/9$\\
Hop (samples) / retained bins & $48/73$ & $64/110$\\
Highest bin (Hz) & 56.25 & 85.16\\
Gaussian widths (hops, bins) & $(16,0.65)$ & $(13,0.45)$\\
$\epsilon$ in \eqref{eq:probe} & $10^{-12}$ & $10^{-10}$\\
$\lambda_0,\lambda_1$ in \eqref{eq:secant} & $10^{-6},0.23$ & $0.0003,0.15$\\
Passes / step fraction & $9/0.77$ & $14/0.75$\\
\bottomrule
\end{tabular*}
\end{table}

\subsection{Correcting motion and reducing excess demand}
For motion channels we set $b_a$ to the negative predicted error. For normalized drive channels with threshold $\ell_a$, we set
\begin{equation}
 b_a=\clip(y_a,-\ell_a,\ell_a)-y_a.\label{eq:drive}
\end{equation}
This penalizes changes below threshold and targets the excess above it. A zero target everywhere can preserve an overload.

With desired spectrum $\vct B$, each inner pass solves
\begin{align}
 \vct u^\star&=\argmin_{\vct u}\|\vct W(\vct H\vct u-\vct B)\|_2^2
             +\rho(f)^2\|\vct u\|_2^2,\nonumber\\
 \rho(f)&=\rho_0[1+(f/f_c)^2].\label{eq:solve}
\end{align}
Diagonal $\vct W$ weights the outputs. After inverse transformation we taper each update, accumulate the fraction in Table~\ref{tab:settings}, and recompute $\vct y$ locally. We restore count units, round, and replay the sequence in the nonlinear twin, checking all 25 servo ticks per command.

For the paired curves, the position, axis, current, and speed weights are 1, 0.105, 1.05, and 0.55, respectively. Current and speed bounds are 0.73 and 0.86. We use $\rho_0=0.14$ and $f_c=7$~Hz. The correction window includes 156 stationary command samples on either side of the timed task. The increment tapers over 90 samples at both ends. Each of three outer iterations applies 95\% of the accumulated change before rounding, then uses the new replay to update \eqref{eq:secant} with the preceding response as its prior.

\section{Experimental Design}
\label{sec:exp}
\subsection{Robot and paired commands}
The six-axis robot has a rated payload of 5~kg and a reach of 912~mm. J1--J3 use eRob110T~V4 modules with a 121:1 reduction and a start--stop torque limit of 217~N\,m. J4--J6 use eRob70T~V4 modules with a 101:1 reduction and a 36~N\,m limit. In order, $N_jK_{t,j}$ is 12.9965, 13.0112, 11.5377, 9.4211, 10.4932, and 8.8406~N\,m/A. We identified J2 and J3 compliance, damping, rotor inertia, and effective torque constants from earlier motions, then froze all parameters and servo settings for both commands.

\begin{figure*}[t]
\centering
\includegraphics[width=\textwidth]{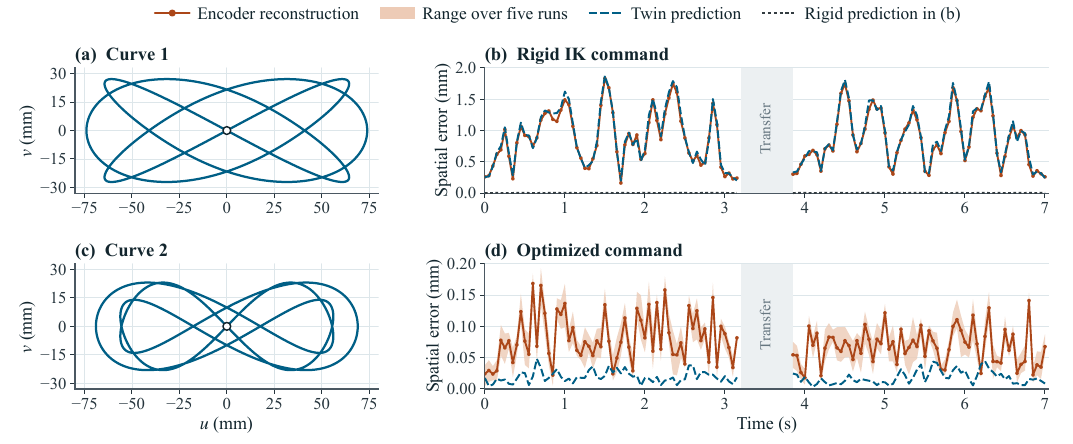}
\caption{(a), (c) The two curves start and end at the open circle. (b), (d) Spatial errors over both curves for each command. Lines join mean error norms at matched instants. Shading spans five reconstructions. The ordinate range in (d) is one tenth that in (b).}
\label{fig:hardware}
\end{figure*}

After model identification we defined two new planar curves for the bare wrist center (Fig.~\ref{fig:hardware}). In millimeters,
\begin{align}
 (u_1,v_1)&=(66\sin3s+8\sin7s,\,26\sin4s+4\sin8s),\nonumber\\
 (u_2,v_2)&=(59\sin3s-10\sin5s,\,20\sin6s+6\sin2s).
 \label{eq:path}
\end{align}
On each curve the phase $s$ runs from 0 to $2\pi$ in 3.20~s. Phase speed rises as $10x^3-15x^4+6x^5$ over the first 15\% of each curve ($x$ from 0 to 1), holds constant, then falls symmetrically. During the 0.65-s transfer the normal offset is $12\sin^4(\pi x)$~mm, with $x$ reset to the elapsed fraction of the transfer. Tracing totals 1.896~m at a peak speed of 665.5~mm/s.

We froze command A (rounded analytic IK) before twin replay. Rigid inverse dynamics gave 67.53~N\,m peak on J2. Three simulated updates to A yielded B. We required spatial RMS below 0.10~mm and planar and absolute normal peaks below 0.20~mm in each planning model (rigid kinematics with linearly interpolated counts for A, coupled twin for B). The twin checked both commands against drive limits, including speeds of 114000, 128000, 219242, 217000, 186000, and 160000 counts/s.

Five pairs used these fixed commands with identical targets, timing, approach, and return. A ran first in pairs 1, 4, and 5. All ten recordings served only for evaluation.

\subsection{Prediction and tracking at matched times}
The drives report all six encoders every 40 commands (20~Hz). We align samples by applied command index. Application and sampling share a drive tick. Each run has 141 groups, including 64 per curve, giving 640 active groups per command.

Let $\vct a$ and $\hat{\vct a}$ be the observed and simulated output encoder counts in local joint coordinates. The six-axis prediction error is
\begin{equation}
 E_q=\sqrt{\frac{1}{6n}\sum_{i=1}^n
        \|\vct a_i-\hat{\vct a}_i\|_2^2},\label{eq:joint}
\end{equation}
where $n$ counts matched groups. For tool reconstruction, $\vct D=\diag(-1,-1,1,1,1,1)$ maps local angles to arm coordinates. We compute
\begin{align}
 \Delta\vct q&=(2\pi/2^{19})\vct D(\vct a-\hat{\vct a}),\nonumber\\
 \vct p_\rec&=\vct F(\vct q_\simu+\Delta\vct q,\vct\eta_\simu).
 \label{eq:recon}
\end{align}
Here $\vct q_\simu$ and $\vct\eta_\simu$ are the simulated angles and structural deflections. Equation~\eqref{eq:recon} replaces the predicted encoder readings with observations while retaining the simulated deflections. We also reconstruct both motions with rigid forward kinematics on measured angles alone.

Predicted and reconstructed tracking errors $\vct e_\simu,\vct e_\rec$ use the same timed target. We report their individual RMS values and $E(\vct e_\rec-\vct e_\simu)$, which retains direction and timing by differencing before aggregation.

A second baseline delays each command by linear interpolation. We fit each joint delay on two other trajectories by minimizing their equally weighted mean squared encoder errors (0--10~ms in 0.05-ms steps). The fitted delays of 3.55, 3.60, 3.45, 3.75, 4.35, and 8.75~ms also define a time advance for command design. Evaluation times stay fixed.

\subsection{Long path with limited drive margin}
\begin{figure*}[t]
\centering
\includegraphics[width=\textwidth]{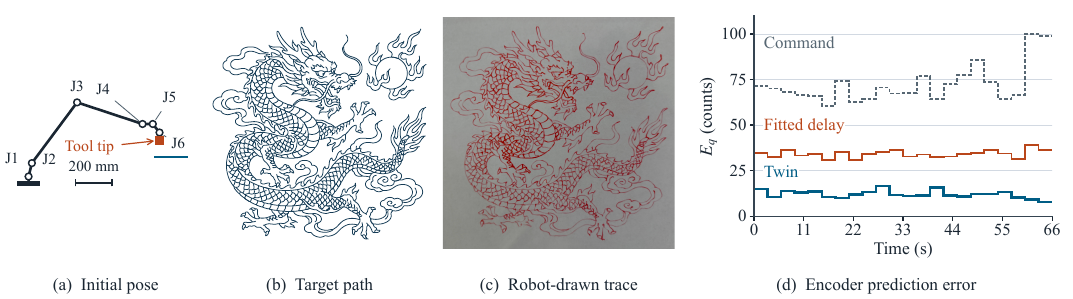}
\caption{The 66-s experiment. The video shows a full run at normal speed. (a) Initial pose in radial projection with the task plane in blue. (b) The 113 target strokes extracted from a drawing generated with Google Generative AI. Pen-up motions are omitted. (c) Photograph of one completed run, cropped and oriented for display. (d) Encoder prediction error during tracing in 3-s windows, pooled over six axes and three runs.}
\label{fig:path}
\end{figure*}

For the 66-s task we extracted 113 strokes from a dragon drawing (Fig.~\ref{fig:path}(a)--(c)). The robot traces 7.071~m in 56.205~s over $144\times143$~mm at up to 377.8~mm/s. A holder of 89.31~g places the free tip 43.5~mm beyond J6. Its target extends 1.0~mm into the plane. We neglect pen mass and compression. Four 3.8-s windows from an earlier 61.75-s traversal informed the parameter fit. This path tests command selection on familiar geometry.

All candidates use one time law. The search starts from a resampled sequence with 11.5-count RMS probes, an 85-Hz cutoff, and a 0.20-s taper. The outputs are three position errors, five normalized currents, and normalized J1 motor speed referred to the output, from position differences. Equation~\eqref{eq:secant} uses $\vct H_0$ and the initial probe command as references. Planar and speed weights are 1.2 and 2.2. Transfers use 15\% of the position correction. A 45-ms taper and 65-ms quintic transition preserve the end pose. Speed limits are 28465, 100206, 219242, 148763, 82882, and 4160 counts/s.

At a common operating point we compare motion rows alone, adding drive rows with $b_a=0$, and targeting excess demand by \eqref{eq:drive}. Within each triplet we fix the response, motion weights, and pass count (Table~\ref{tab:ablation}).

\section{Results}
\label{sec:res}
\subsection{Predicting a fixed command}
On the 20-kHz planning grid, spatial RMS was 0.0033~mm for A (rigid) and 0.0211~mm for B (twin). Respective planar peaks were 0.0051 and 0.0570~mm and absolute normal peaks were 0.0078 and 0.0447~mm. Both passed. In the twin, $R$ rose from 0.783 to 0.850 at unchanged duration.

\begin{table}[t]
\caption{Tracking and prediction on identical 20-Hz samples}
\label{tab:pair}
\centering
\begin{tabular*}{\columnwidth}{@{\extracolsep{\fill}}llrrrr@{}}
\toprule
Input & Predictor & Forecast & Reconstructed & Residual & $E_q$\\
& & \multicolumn{3}{c}{Spatial RMS (mm)} & (counts)\\
\midrule
A & Rigid & 0.0040 & 0.9740 & 0.9740 & 110.84\\
A & Twin  & 1.0074 & 0.9740 & 0.0838 & 5.05\\
B & Twin  & 0.0212 & 0.0831 & 0.0804 & 5.01\\
\bottomrule
\end{tabular*}
\end{table}

At the 800-Hz command instants, successive nonlinear replays of A and the three updates gave spatial RMS values of 0.9817, 0.2428, 0.0553, and 0.0211~mm. All three updates preceded the first robot trial.

For the same observations of A (Table~\ref{tab:pair}), $E_q$ is 110.84 counts for rigid tracking, 42.65 for fitted delays, and 5.05 for the twin. J3 has the largest rigid error, 196.04 counts, versus 4.53 for the twin (Fig.~\ref{fig:encoder}). For B, delays give 41.73 counts and the twin 5.01.

Across pairs, $\vct a_B-\vct a_A$ has RMS 94.91 counts. Predicting this change from the command difference gives 8.82 counts RMS error, versus 4.43 with $\hat{\vct a}_B-\hat{\vct a}_A$. The twin improves every pair independently of structural reconstruction. For A and B, current prediction errors are 0.367 and 0.451~A RMS against measured currents of 3.329 and 3.365~A RMS.

\subsection{Tracking after command optimization}
For the twin, $E_q$ barely changes (Table~\ref{tab:pair}), yet spatial RMS falls from 0.9740 to 0.0831~mm (91.5\%), planar RMS from 0.8913 to 0.0537~mm, and normal RMS from 0.3929 to 0.0635~mm. All pairs improve (Table~\ref{tab:runs}), with a mean spatial reduction of 0.8909~mm (sample standard deviation 0.0047~mm).

\begin{table}[t]
\caption{Reconstructed spatial RMS in each robot trial (mm)}
\label{tab:runs}
\centering
\begin{tabular*}{\columnwidth}{@{\extracolsep{\fill}}lrrrrr@{}}
\toprule
Pair & 1 & 2 & 3 & 4 & 5\\
\midrule
A, rigid IK &0.9813&0.9727&0.9702&0.9770&0.9690\\
B, optimized &0.0867&0.0796&0.0816&0.0823&0.0852\\
\bottomrule
\end{tabular*}
\end{table}

Rigid reconstruction alone gives 1.0317~mm for A and 0.3821~mm for B (63.0\%). The gain thus persists but depends on the deflection model. For B, sampled planar and absolute normal peaks from \eqref{eq:recon} are 0.1614 and 0.1785~mm.

\subsection{Selecting a command for the long path}
Direct IK achieves 0.00423~mm geometric RMS at active 800-Hz instants. Replaying it in the twin gives 2.3375~mm spatial RMS and $R=3.307$. J3 demands 717.53~N\,m against a 217-N\,m limit.

We applied a fourth-order forward-backward Butterworth filter to IK at 4, 5, 6, 6.2, 6.4, 6.6, 6.8, 7, 8, 10, and 12~Hz and a split cutoff (J1 at 8~Hz, others at 6~Hz), with and without time advance. Four higher cutoffs (16, 20, 25, 32~Hz) used no advance. All 28 sequences preserve endpoints and use integer counts.

Eight pass the demand check and four also pass speed limits. Of these, split filtering with advance gives the best simulated RMS of 1.2379~mm ($R=0.994$, $V=0.946$). Only the twin command, at 0.0663~mm ($R=0.988$, $V=0.943$), ran on hardware.

\begin{table}[t]
\caption{Single virtual updates at the same operating point}
\label{tab:ablation}
\centering
\begin{tabular*}{\columnwidth}{@{\extracolsep{\fill}}lrrrr@{}}
\toprule
Setting & 1 & 2 & 3 & 4\\
\midrule
Normal weight &1.15 &1.00 &0.95 &0.85\\
Current weight &1.4 &2.0 &2.4 &3.2\\
Current bound &0.78 &0.75 &0.71 &0.67\\
Speed bound &0.94 &0.94 &0.93 &0.92\\
$\rho_0$ &0.055 &0.058 &0.060 &0.065\\
$f_c$ (Hz) &32 &29 &27 &25\\
\midrule
$R$, motion only &4.943&3.492&3.217&2.899\\
$R$, hold drive signals &1.414&1.302&1.355&1.283\\
$R$, reduce excess &1.161&1.104&1.073&1.040\\
\bottomrule
\end{tabular*}
\end{table}

\begin{figure}[t]
\centering
\includegraphics[width=\columnwidth]{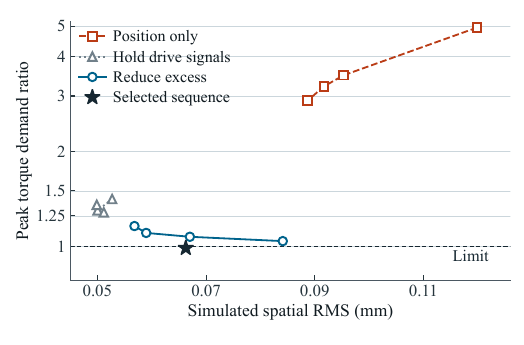}
\caption{Simulated response to twelve matched updates in Table~\ref{tab:ablation}. Each curve joins four inverse settings. The logarithmic vertical axis shows $R$. The star marks the separate command after local refinement and full replay.}
\label{fig:trade}
\end{figure}

\subsection{Why the drive target changes the decision}
From 0.0637~mm RMS and $R=1.286$, all motion-only updates raise demand (Table~\ref{tab:ablation}). Holding drive signals nearly fixed minimizes error (0.0499--0.0527~mm) but leaves overloads. Targeting excess demand gives $R=1.040$--$1.161$ at 0.0568--0.0841~mm RMS (Fig.~\ref{fig:trade}). For setting 4, this cuts the number of intervals with torque exceedances from 666 to six relative to holding drive signals fixed.

With common current normalization, the four updates match the original excess-reduction candidates within three counts per entry. At demand or error peaks the planner tested individual settings, smoothed blends, tapered blending toward a previous command, and Gaussian smoothing over 1.2--5 samples.

To correct persistent position peaks we computed a local Jacobian $\vct J$ in mm/count with 10-count perturbations. Let $r_j$ be the peak demand ratio for axis $j$ in the interval and let $\vct D_w$ have diagonal entries $\clip(1.04-r_j,0.15,1)$. The local increment is
\begin{equation}
 \Delta\vct c=\gamma\vct D_w\vct J^\tp
 (\vct J\vct D_w\vct J^\tp+10^{-6}\vct I)^{-1}\vct b_p.
 \label{eq:local}
\end{equation}
Here $\vct b_p$ is the negative predicted position error, Gaussian smoothed with a 3.5-sample width and advanced by four commands. We tested $\gamma=0.65$ and 1, tapering, rounding, and replaying each candidate. The weighting shifts corrections away from heavily loaded joints.

One local pass gave $R=0.988$ and a 0.2368-mm planar peak. A second changed 350 of 52\,801 groups in two intervals. J2 peaked at 214.46~N\,m with 2.54~N\,m of predicted margin. Neither current nor voltage clipped during replay.

\begin{figure*}[t]
\centering
\includegraphics[width=\textwidth]{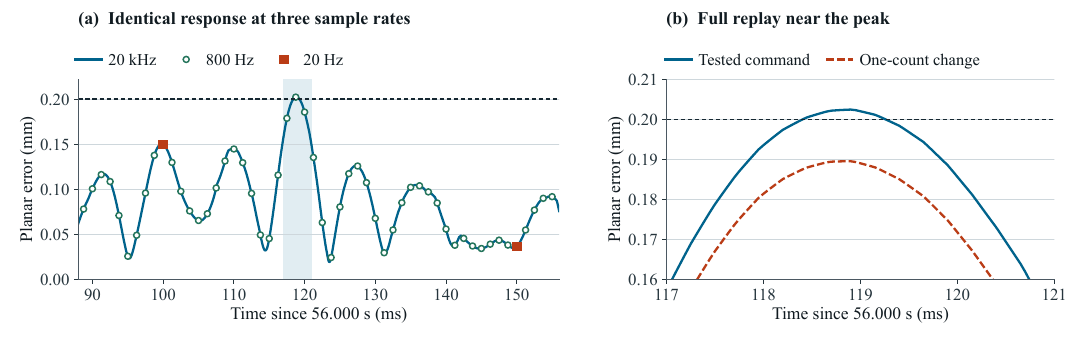}
\caption{Planar error in simulation on the long path. (a) The same response sampled at three rates. The band identifies the interval enlarged in (b). (b) A one-count local change to J1 reduces the peak in a full replay. Only the original command was tested on hardware.}
\label{fig:peak}
\end{figure*}

\subsection{What a full-rate check reveals}
At 20~kHz, the tested command gives simulated planar and absolute normal peaks of 0.20245 and 0.17792~mm. Planar error exceeds 0.20~mm for 17 servo ticks (0.85~ms). Sampling at the feedback times gives a peak of 0.1826~mm. Only one of 40 possible 20-Hz phases on the command grid captures the exceedance, yet spatial RMS spans just 0.0650--0.0677~mm.

In a further simulation (Fig.~\ref{fig:peak}), J1 has the largest sensitivity along the peak planar error direction ($9.00~\mu$m/count). Subtracting one count at J1 indices 44877--44905 lowers the local peak to 0.18954~mm. The global peak shifts to 28.8257~s and falls to 0.19781~mm. Both drive ratios are unchanged to three decimals.

\subsection{Transfer of the selected long-path command}
Three of seven runs finished, one ended before tracing, and three partial records ended at 8.65, 10.25, and 42.35~s. Each full run sampled 1125 active groups across 112 strokes, missing one 33.44-ms stroke. Commands, fitted delays, and the twin gave pooled $E_q$ of 72.58, 34.20, and 12.23 counts. The twin gave the lowest error in all 22 windows (Fig.~\ref{fig:path}(d)). Its error over 1040 active groups in partial runs was 12.34 counts versus 12.89 at matching indices in full runs.

Spatial RMS was 0.2535, 0.2590, and 0.2575~mm by run. Pooled predicted, reconstructed, and residual RMS were 0.0661, 0.2567, and 0.2522~mm. Current feedback error was 0.771~A RMS against 4.978~A measured. Equation~\eqref{eq:ratios} uses prelimit demand.

At 27.20~s the mean normal residual reached $-0.8892$~mm. J2 and J3 encoder residuals ($-57.67$, $+68.33$ counts) and sensitivities ($+8.58$, $-5.23~\mu$m/count) each have opposite signs. Their contributions add to $-0.8522$~mm. Subtracting both linearized terms lowers normal residual RMS from 0.1937 to 0.0137~mm across active samples.

For a separate drawing of a robotic helmet (23 strokes, 3.648~m), the robot executed a 29.985-s command planned with the physics-based twin. The 507 active groups covered 22 strokes and gave $E_q=6.57$ counts. The predicted and reconstructed spatial tracking errors were 0.1159 and 0.1612~mm RMS, respectively. The spatial residual was 0.1241~mm RMS. Calibration used a 3.8-s interval on this path.

\section{Discussion and Conclusion}
For A, fitted delays left an encoder prediction error of 42.65 counts RMS. The twin reduced that error to 5.05 counts and predicted the change from A to B with an RMS error of 4.43 counts. At fixed timing, tracking improved in all five pairs. Spatial RMS fell by 91.5\% with modeled deflection and 63.0\% with rigid kinematics alone.

On the long path, the single update with the lowest simulated RMS exceeded the torque limit. Targeting excess demand and checking every tick yielded a predicted peak of 98.8\% of the limit. Our 20-Hz comparisons concern matched instants. Independent high-rate tool measurements would resolve motion between samples and contact effects.

\section*{Acknowledgment}
The author is employed by ZeroErr Control Co., Ltd., which manufactures the actuators used in the experiments. The company funded this work in full through its internal research and development budget.

The author used Google Generative AI for the source drawing underlying Fig.~\ref{fig:path}(b) and (c), and OpenAI Codex for literature review, drafting and revising the abstract and Sections I--V, and scripting data analysis and plots. The author takes responsibility for the article.

\end{document}